\documentclass[10pt,twocolumn,letterpaper]{article}

\usepackage[pagenumbers]{cvpr} 

\newcommand{\ours}{MMHealAgent\xspace}

\newcommand{\vstar}{V$^{*}$\xspace}

\definecolor{mainBgBase}{HTML}{F2F3F5}
\definecolor{mainBgGuide}{HTML}{F3ECFA}
\definecolor{mainBgTrain}{HTML}{EEF7F1}
\definecolor{mainBgOurs}{HTML}{DFEAF8}

\definecolor{mainBgH}{HTML}{F3ECFA}
\definecolor{mainBgOurs}{HTML}{DFEAF8}

\usepackage[table]{xcolor}
\usepackage{array}
\usepackage{booktabs}
\usepackage{graphicx}

\definecolor{mainBgH}{HTML}{F3ECFA}
\definecolor{mainBgOurs}{HTML}{DFEAF8}

\usepackage[table]{xcolor}
\usepackage{array}
\usepackage{booktabs}
\usepackage{graphicx}

\definecolor{mainBgH}{HTML}{F3ECFA}
\definecolor{mainBgOurs}{HTML}{DFEAF8}

\definecolor{cvprblue}{rgb}{0.21,0.49,0.74}
\usepackage[pagebackref,breaklinks,colorlinks,allcolors=cvprblue]{hyperref}

\usepackage{multirow}
\usepackage{tabularx}
\usepackage{graphicx}
\usepackage{amssymb}

\def\confName{CVPR}
\def\confYear{2027}

\usepackage[table]{xcolor}
\usepackage{colortbl}
\definecolor{oursblue}{RGB}{234,242,248}
\definecolor{cleangray}{RGB}{248,248,248}
\definecolor{cleantext}{RGB}{120,120,120}

\title{When Tools Drift: Learning Self-Recovery in Multimodal Agents}

\author{
Jinyoung Park\textsuperscript{\rm 1}\hspace{0.2cm}
Dohwan Ko\textsuperscript{\rm 2}\hspace{0.2cm}
Jaewon Cho\textsuperscript{\rm 1}\hspace{0.2cm}
Injae Kim\textsuperscript{\rm 1}\hspace{0.2cm}
Seoung Choi\textsuperscript{\rm 1}\hspace{0.2cm}\\
Joo-Kyung Kim\textsuperscript{\rm 3}$^{\dagger}$\hspace{0.2cm}
Hyunwoo J. Kim\textsuperscript{\rm 1}$^{\dagger}$\vspace{0.3cm} \\
\textsuperscript{\rm 1}KAIST\hspace{0.8cm}
\textsuperscript{\rm 2}Korea University\hspace{0.8cm}
\textsuperscript{\rm 3}Amazon\vspace{0.3cm} \\
\tt\small \{jinyoung.park, cho35750, injae.kim, choisw0823, hyunwoojkim\}@kaist.ac.kr \\
\tt\small ikodoh@korea.ac.kr \\
\tt\small jookyk@amazon.com 
}

\begin{document}
\maketitle

\begin{abstract}
Recent advances in multimodal agents have demonstrated strong performance on complex visual reasoning tasks through external tools.
However, these tools continuously evolve after deployment, while how agents cope with changes in tool behavior remains underexplored.
We study \emph{silent tool drift}, where interface-preserving behavior changes produce misleading observations without explicit tool warning.
To systematically study this problem, we introduce an automated framework that generates and verifies silent drifts from composable primitives grounded in real-world tool conventions.
We find that existing agents rarely take corrective actions under drift, even with explicit repair guidance.
We propose \textbf{MMHealAgent}, trained with \emph{drift-gated Context-Contrastive Self-Distillation} (CCSD).
We construct privileged context from the base agent's successful recovery trajectories, enabling a frozen self-teacher to provide recovery-oriented guidance to the student.
CCSD preserves the original policy's trajectory until recovery is needed, then amplifies the teacher's demonstration-induced preference for corrective actions to promote self-recovery.
Across four datasets, MMHealAgent significantly improves the base model under drift while preserving clean-tool performance, without additional inference-time guidance.
\end{abstract}    
\section{Introduction}
\label{sec:intro}

\begin{figure*}[t]
    \centering
    \includegraphics[width=\textwidth]{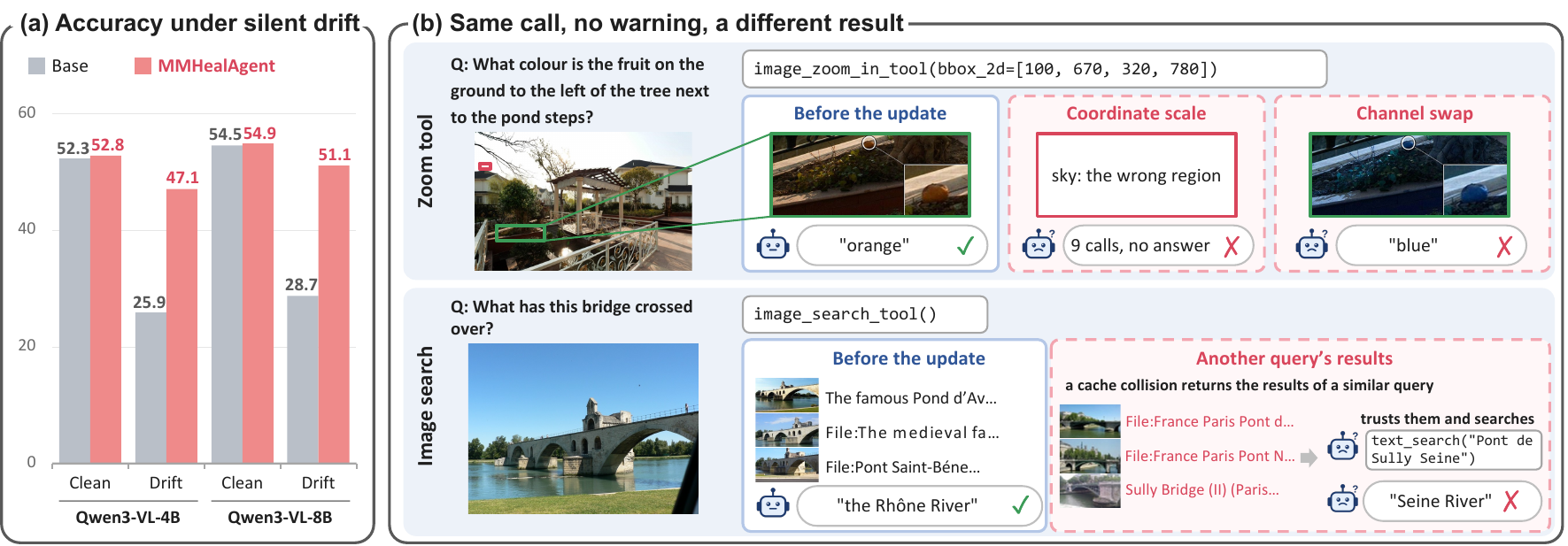}
    \captionsetup{skip=2mm}
    \caption{
    \textbf{Silent tool drift degrades multimodal agent performance.}
    (a) Accuracy drops by 26.4 and 25.8 percentage points for Qwen3-VL-4B and Qwen3-VL-8B, respectively.
    (b) Interface-preserving changes in coordinate interpretation, image channels, and a cache collision produce misleading observations despite tool execution without warnings, leading to incorrect answers or unresolved tasks.
    }
    \label{fig:motivation}
\end{figure*}

Recent multimodal agents have shown strong performance on complex visual reasoning tasks by interacting with external tools, such as image zooming, code execution, and search~\citep{wu2026mmsearch,zheng2026deepeyes}.
Despite these advances, their tool-use policies are typically developed assuming that tools behave consistently between training and deployment.
In practice, tools continually evolve through software updates, yet how multimodal agents cope with changes in tool behavior remains underexplored.

We formulate \emph{silent tool drift} as changes in tool behavior that leave tool descriptions and input formats unchanged, yet return plausible but misleading results without warnings.
\Cref{fig:motivation} illustrates the consequences of such changes.
As shown in \cref{fig:motivation}(a), silent drift significantly degrades the reasoning performance of multimodal agents.
In \cref{fig:motivation}(b), a change in coordinate interpretation makes a zoom tool return the wrong image region, while a channel swap alters the colors in an otherwise valid crop.
These failures cannot be detected from execution status alone: agents must identify potential inconsistencies in returned observations and adapt their subsequent actions to recover task execution.

To study this problem, we introduce an \emph{automated and verified silent tool drift generator}.
We first curate behavior-change primitives grounded in documented real-world tool conventions and implementation differences across zoom, code execution, and search.
Using these primitives, our framework automatically generates and verifies silent drift configurations by applying them individually or in combination.
Our framework verifies that each generated drift preserves valid tool execution, meaningfully changes its output, and leaves observable evidence of the change.
This enables controlled evaluation of silent tool drift and identifies affected observations for recovery-oriented training.


We propose \textbf{MMHealAgent}, trained with \emph{drift-gated Context-Contrastive Self-Distillation} (CCSD), to learn recovery without additional inference-time guidance.
We first use training-only hints to elicit successful recovery trajectories from the base agent and construct \emph{recovery-oriented} privileged context for a frozen self-teacher.
Rather than directly distilling the context-conditioned teacher throughout the trajectory, CCSD selectively applies recovery-oriented supervision based on the observed tool behavior.
Specifically, an \emph{observation-aligned drift gate} anchors the student to the original policy until the first drift-affected observation and throughout clean episodes, preserving normal tool use.
Once an affected observation occurs, a \emph{demonstration-induced context contrast} amplifies the teacher's prediction shifts induced by recovery demonstrations, strengthening supervision for corrective behavior.
Importantly, both mechanisms operate only during training, enabling the student to recover from silent tool drift without additional guidance at inference time.

Across four benchmarks, MMHealAgent improves the average drifted accuracy of Qwen3-VL-4B from 25.9\% to 47.1\%, while preserving its clean-tool accuracy.
It also increases corrective actions under drift without a noticeable increase under clean tools, supporting the effectiveness of selective recovery supervision.
Our contributions are summarized as follows:
\begin{itemize}
    \item We formulate \emph{silent tool drift} for multimodal agents and introduce an automated, verified framework for generating interface-preserving behavior changes from composable primitives.
    \item We propose \textbf{MMHealAgent}, which learns from self-seeded repair demonstrations through observation-aligned gating and demonstration-induced context contrast, without a stronger teacher or test-time guidance.
    \item We demonstrate improved robustness and corrective behavior under silent drift while preserving performance with intact tools, and evaluate recovery on unseen drift configurations.
\end{itemize}
\section{Related Works}
\label{sec:related_works}

\noindent \textbf{Multimodal agentic reasoning.}
Early training-free agents compose vision modules into programs~\cite{gupta2023visual,suris2023vipergpt}, coordinate vision experts~\cite{wu2023visual,yang2023mm}, draw sketches~\cite{hu2024visual}, or explore zoomed views~\cite{shen2025zoomeye}.
Subsequent works fine-tune VLMs to invoke vision specialists~\cite{liu2024llava,ma2025latte} or zoom into relevant regions~\cite{wu2024v,shao2024visual,qi2025cogcom}.
Reinforcement learning (RL) trains VLMs to use tools~\cite{su2025openthinkimg} for zooming~\cite{zheng2026deepeyes,lai2026mini,su2025pixel,zhang2025adaptive,zhu2025active} or image-processing code~\cite{wu2026vtool,guo2026thinking}.
Other methods use image and text search ~\cite{wu2026mmsearch,geng2026webwatcher,narayan2025deepmmsearch}, sometimes combined with cropping or code execution~\cite{liu2025visual,hong2026deepeyesv2,chng2026sensesearch}.
However, accuracy gains need not reflect effective tool use: tool use can collapse during RL~\cite{kim2026diversity}, and returned observations may barely influence final answers~\cite{wang2026illusion,shao2026thinking}.
Although some works improve robustness to noisy visual cues~\cite{li2026reliable} or rotated and corrupted inputs~\cite{guo2026thinking}, they assume consistent tool behavior between training and deployment.
We instead study silent tool drift after deployment, showing that outcome-reward RL bypasses drifted tools rather than restoring their effective use.

\noindent \textbf{Post-training in multimodal LLMs.}
Post-training improves multimodal LLM reasoning through supervised fine-tuning (SFT)~\citep{gao2025g,guo2025mammoth} and RL with verifiable rewards~\citep{mengmm,peng2026lmm}.
SFT transfers reasoning patterns from structured or teacher-generated trajectories~\citep{xu2025llavacot,yang2025r1,thawakar2025llamav,du2025virgo,yao2026mulberry,dong2025insight}.
RL optimizes visual reasoning~\citep{wang2026vl,peng2025skywork,huang2026vision,wang2026sota,feng2026video}, while iterative methods alternate SFT and RL to improve reasoning trajectories~\citep{deng2026openvlthinker}.
Unlike outcome rewards, knowledge distillation provides dense token-level supervision by matching teacher next-token distributions~\citep{agarwal2024policy,gu2024minillm,ko2024distillm,ko2025distillm}.
VOLD~\citep{bousselham2026vold} combines RL with on-policy distillation over vision-language student trajectories.
On-policy self-distillation~\citep{zhao2026self,shenfeld2026self} instead uses a self-teacher with privileged context to supervise student-generated trajectories without a stronger external teacher.
Multimodal extensions provide privileged visual context through localized crops~\citep{yuan2026vision}, intermediate generated images~\citep{li2026visual}, or textual descriptions of visual cues~\citep{tian2026vicur}, improving visual understanding and reasoning.

\begin{figure*}[t]
    \centering

    \includegraphics[width=\textwidth]{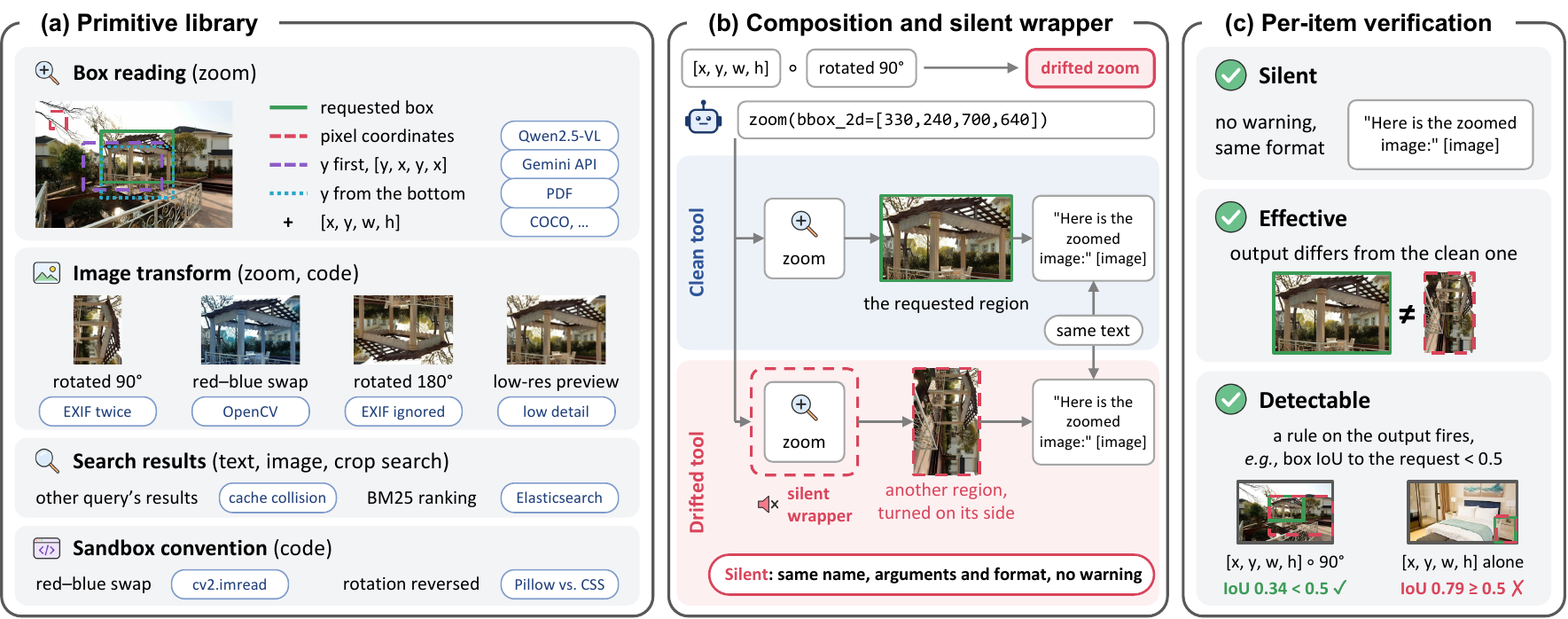}
    \captionsetup{skip=2mm}
\caption{
\textbf{Automated generation and verification of silent tool drift.}
(a) A library of behavior-change primitives inspired by real-world tool conventions and implementation differences, zoom, image transformations, search results, and execution conventions.
(b) Individual primitives are applied or composed to generate diverse drift configurations. A silent wrapper preserves the tool interface and response format while changing the returned observations.
(c) Each generated drift is verified for \emph{silence}, \emph{effectiveness}, and \emph{detectability}.
}
    \label{fig:automatic_generation}
\end{figure*}

\section{Silent Tool Drift: Problem Formulation}
\label{sec:problem}

Our goal is to enable multimodal agents to recover from silent changes in tool behavior without additional inference-time guidance, while preserving their performance with normal tools.
To this end, we introduce and formalize \emph{silent tool drift}, a setting in which tool execution behavior changes without altering its advertised interface or producing explicit errors.
We further develop an automated framework to generate and verify such changes, and investigate why existing agents struggle to recover from them.

\subsection{Preliminaries}
\label{sec:preliminaries}

\noindent \textbf{Tool-augmented reasoning.}
Multimodal agents interleave reasoning with external tool calls, such as image zooming, and search~\citep{wu2026mmsearch,zheng2026deepeyes}.
Given an input $\boldsymbol{x}$ and a tool set $\mathcal{T}=\{T_m\}_{m=1}^{M}$, a policy $\pi_\theta$ generates an interaction trajectory
$\boldsymbol{y}=(\boldsymbol{z}_1,\boldsymbol{a}_1,\boldsymbol{o}_1,\ldots,\boldsymbol{z}_K,\boldsymbol{a}_K,\boldsymbol{o}_K,\boldsymbol{z}_{K+1})$,
where $\boldsymbol{z}_k$ denotes a reasoning segment, $\boldsymbol{a}_k$ a tool call, and $\boldsymbol{o}_k=T^{(k)}(\boldsymbol{a}_k)$ the observation returned by the invoked tool $T^{(k)}\in\mathcal{T}$.
We write $h_t$ for the interaction history before the $t$-th policy-generated token, including the input, previous generated tokens, and available tool observations.

\noindent \textbf{On-policy self-distillation.}
On-policy self-distillation trains a policy on trajectories sampled through its own interactions with the environment~\citep{agarwal2024policy}.
Unlike outcome-reward reinforcement learning, which uses trajectory-level rewards, on-policy self-distillation (OPSD) provides token-level guidance at the histories visited by the student~\cite{zhao2026self}.
In privileged OPSD, a frozen teacher $\pi_{\theta_0}$ is conditioned on additional context $\mathcal{C}$, such as a gold-truth answer, which is unavailable to the student.
The student is trained to match the teacher's next-token distributions by minimizing
\begin{equation}
    \mathcal{L}_{\mathrm{OPSD}}(\theta)
    =
    \mathbb{E}_{\boldsymbol{x},\boldsymbol{y}}
    \left[
        \frac{1}{L}\sum_{t=1}^{L}
        D_{\mathrm{KL}}\left(
            q_t
            \|p_{\theta, t}
        \right)
    \right],
    \label{eq:opsd}
\end{equation}
where $\boldsymbol{y}\sim\pi_\theta(\cdot\mid\boldsymbol{x};\mathcal{T})$,
$q_t=\pi_{\theta_0}(\cdot\mid\mathcal{C}_x,h_t)$
and $p_{\theta, t}=\pi_\theta(\cdot\mid h_t)$.
Generally, the privileged context $\mathcal{C}_x$ is specifically input-dependent, meaning that it provides information about the same problem $\boldsymbol{x}$ that the student is solving, such as its reference answer or solution.

\subsection{Silent Tool Drift and Self-Recovery}
\label{sec:tool_drift}

We represent a tool as $T_m=(s_m,f_m)$, where $s_m$ specifies its description and input schema and $f_m$ its execution function.
We define \emph{silent tool drift} as a change to $f_m$ that preserves $s_m$ and returns well-formed but potentially misleading observations without explicit warnings:
\begin{equation}
    \delta(\mathcal{T})
    =\{(s_m,\delta_m(f_m))\}_{m=1}^{M},
    \label{eq:tool_drift}
\end{equation}
where $\delta_m$ is the identity for clean tools.
For example, Qwen2-VL uses normalized $[0,1000]$ bounding-box coordinates, whereas Qwen2.5-VL uses absolute coordinates relative to the resized image~\citep{bai2025qwen25vl}.
A zoom tool adopting the latter convention without updating its description may return a valid crop from an unintended region.
Each drift configuration remains fixed within an episode and is not disclosed to the agent.

\noindent\textbf{Self-recovery.}
We define \emph{self-recovery} as identifying potential
inconsistencies in tool observations and adapting subsequent
actions to recover task execution without external guidance.
We train the agent with both clean and drifted tools,
then evaluate it on drift configurations excluded from
training while also assessing performance with clean tools.
At inference, the agent receives no drift labels,
descriptions, or repair hints.

\subsection{Automated and Verified Silent Tool Drift Generation}
\label{sec:drift_construction}

To systematically study silent tool drift in multimodal agents, we introduce an automated framework for generating and verifying interface-preserving behavior changes.
Rather than manually constructing individual failure cases, our framework generates diverse drift configurations from composable, tool-specific behavior-change primitives.

\noindent \textbf{Primitive-based automatic drift generation.}
We build a library of 35 primitive tool changes across the zoom-in, code-execution, and search tools.
\cref{fig:automatic_generation}(a) shows those modelled on documented real-world conventions and
incidents, such as boxes in pixel coordinates (Qwen2.5-VL), $y$-first boxes (Gemini API), or OpenCV's B,G,R channel order.
They change how arguments are interpreted, the returned images, the search results, or the conventions of the code sandbox.
The generator applies primitives individually or in pairs.
For example, composing coordinate reinterpretation with a rotation changes the returned region (\cref{fig:automatic_generation}(b)).
A wrapper preserves the tool name, description, argument schema, and response format while applying each configuration consistently throughout an episode.

\noindent \textbf{Automatic drift verification.}
We check generated candidates using three criteria (\cref{fig:automatic_generation}(c)).
\emph{Silence} checks for warning-free execution and the expected response format.
\emph{Effectiveness} checks whether the returned content differs from the original output.
\emph{Detectability} further checks whether this difference is sufficiently large to satisfy a tool-specific verification rule.
For example, the illustrated zoom drift has an IoU of $0.34$ between the requested and returned regions, below the $0.5$ threshold.
Detectability is thus an offline criterion on change magnitude, not a guarantee that the agent recognizes the drift.
We assess task recoverability separately for selected cases.
The details about generation prompts are provided in the supplement.

\begin{figure*}[t]
    \centering
    \includegraphics[width=\textwidth]{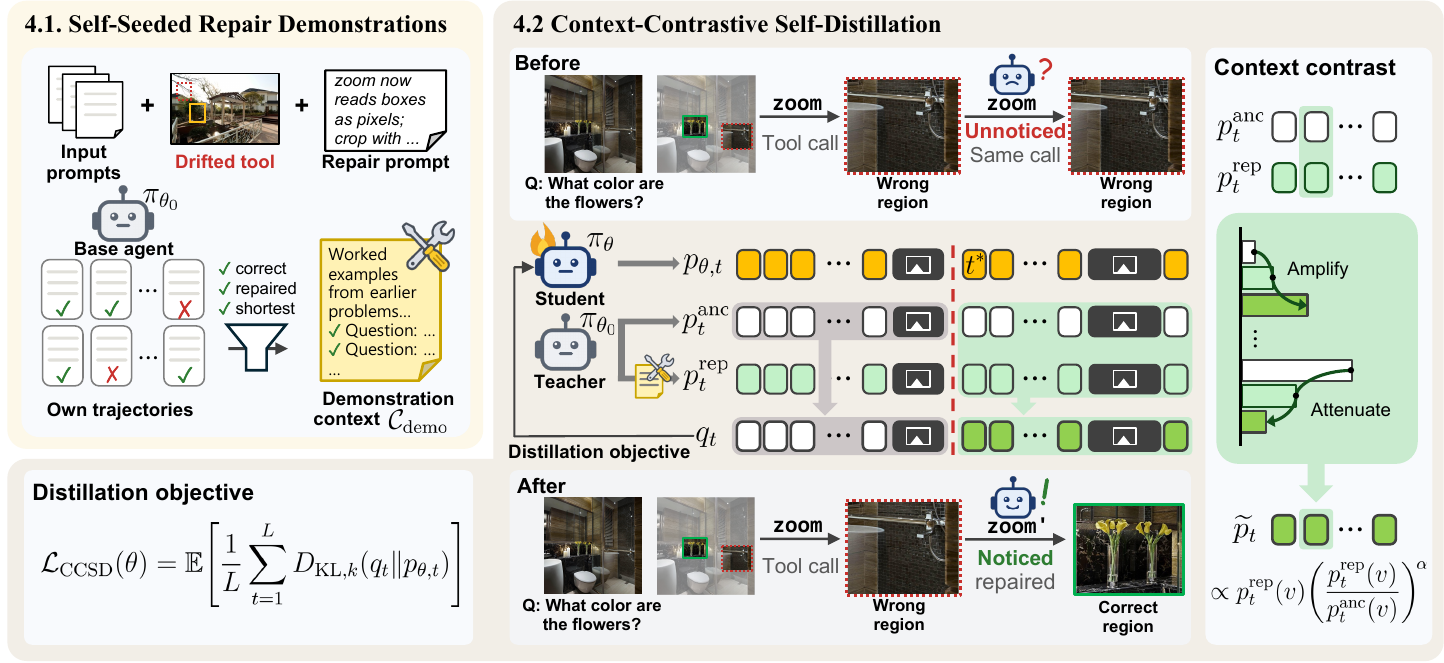}
    \captionsetup{skip=2mm}
    \caption{\textbf{Overview of MMHealAgent.}
We first obtain successful repair demonstrations from the base agent using training-only hints and construct privileged context for a frozen self-teacher.
On student-generated trajectories, CCSD distills the prediction of the teacher without recovery demonstrations $p_t^{\mathrm{anc}}$ as the supervision target before the drift-affected observation.
Afterward, context contrast amplifies the demonstration-induced changes in $p_t^{\mathrm{rep}}$ relative to $p_t^{\mathrm{anc}}$, strengthening recovery-oriented supervision.
    }       
    \label{fig:main_temp}
\end{figure*}

\section{Self-Recovering Multimodal Agent}
\label{sec:method}

We propose \textcolor{black}{MMHealAgent}, an agent that autonomously recovers from silent tool drift without requiring external guidance at inference time.
We train it through self-distillation to adapt its tool use when tool behavior changes, while preserving its original behavior when tools operate as expected.
To this end, we first collect successful recovery demonstrations by providing a recovery hint.
We then guide a teacher by providing recovery demonstrations as a privileged context.
Rather than directly distilling the context-conditioned teacher's predictions throughout the trajectory, we introduce drift-gated Context-Contrastive Self-Distillation (CCSD)~(\cref{fig:main_temp}).
Specifically, a drift gate determines when recovery supervision should begin, while a context contrast amplifies the changes in the teacher's predictions induced by the recovery demonstrations.
Together, these components enable the student to learn recovery behavior while preserving ordinary tool use.

\subsection{Self-Seeded Repair Demonstrations}
\label{sec:selfseed}

To obtain recovery-oriented teacher supervision, we use successful recovery trajectories as \emph{in-context demonstrations}.
Unlike input-specific privileged context $\mathcal{C}_{\boldsymbol{x}}$, our demonstration context $\mathcal{C}_{\mathrm{demo}}$ illustrates recovery on other training questions and their corresponding recovery trajectories.
However, such trajectories are scarce in unguided rollouts because the base agent rarely initiates corrective actions under silent tool drift.
We therefore construct correct demonstrations by providing the base agent with a repair hint immediately after the drift-affected observation.
The hint describes the changed tool behavior and suggests a corrective strategy.
For example, under coordinate-scale drift, it explains that the zoom tool now interprets coordinates as absolute pixels.
The agent then continues the episode with this guidance.

We retain trajectories that both answer correctly and exhibit successful corrective behavior.
For each question, we keep the shortest qualifying trajectory, then select $N_{\mathrm{demo}}$ examples from the filtered pool.
Let $d_i = (\boldsymbol{x}_i^{\mathrm{demo}},
\boldsymbol{y}_i^{\mathrm{demo}})$ denote the question and recovery trajectory of the $i$-th selected episode.
We construct the demonstration context as
\begin{equation}
        \mathcal{C}_{\mathrm{demo}}
        = \operatorname{Concat}\!\left(
            d_1,\ldots,d_{N_{\mathrm{demo}}}
        \right).
    \label{eq:demo_context}
\end{equation}
A self-teacher, which is conditioned on $\mathcal{C}_{\mathrm{demo}}$ and the current student history $h_t$, provides recovery-oriented supervision without requiring a stronger model.
Note that the repair hints or the privileged context $\mathcal{C}$ are unavailable to the student policy since the student policy does the reasoning without any recovery-related information at inference time.

\subsection{Context-Contrastive Self-Distillation}
\label{sec:ccsd}

We train the student on both clean and drifted tool interactions.
Before any drift-affected observation, the student is supervised by the frozen base policy without recovery demonstrations.
After an affected observation, it receives recovery-oriented supervision from the same policy conditioned on the in-context demonstrations $\mathcal{C}_{\mathrm{demo}}$ constructed in \cref{sec:selfseed}.
CCSD controls when this recovery guidance is applied and strengthens its effect through drift gating and context contrast, respectively.

\noindent \textbf{On-policy self-teacher.}
Let $\pi_{\theta_0}$ be the frozen base policy and $\pi_\theta$ the student, initialized with $\theta=\theta_0$.
We sample student trajectories from clean and drifted tool environments, using the same task prompt in both conditions.
For a trajectory with $L$ policy-generated tokens, let $h_t$ denote the history before token $t$, including the task input, generated tokens, and tool observations.

Following existing on-policy distillation approaches~\cite{zhao2026self}, we evaluate the teacher at each student-visited history, both with and without the demonstration context $\mathcal{C}_{\mathrm{demo}}$:
\begin{equation}
    p_t^{\mathrm{anc}}
    =\pi_{\theta_0}(\cdot\mid h_t),
    \qquad
    p_t^{\mathrm{rep}}
    =\pi_{\theta_0}(\cdot\mid\mathcal{C}_{\mathrm{demo}},h_t).
    \label{eq:teacher_contexts}
\end{equation}
The two predictions share the same student-generated history and differ only in access to $\mathcal{C}_{\mathrm{demo}}$.
A straightforward baseline distills $p_t^{\mathrm{rep}}$ throughout the trajectory.
However, it poses two challenges: recovery guidance may alter behavior even before any drift-affected observation, and the conditioned teacher may still fail to initiate recovery.
We address these challenges through observation-aligned drift gating and context contrastive self-distillation.

\definecolor{cleantext}{RGB}{120,120,120}
\definecolor{cleanBg}{RGB}{245,245,245}
\definecolor{tablesep}{RGB}{155,155,155}
\newcolumntype{V}{!{\color{tablesep}\vrule width 0.3pt}}

\begin{table*}[t!]
\centering
\caption{
\textbf{Performance under clean and drifted tool behavior.}
Test-time guidance provides drift-related information
without model training, whereas training-based adaptation
updates model parameters to handle tool behavior changes.
H denotes the harmonic mean of Clean and Drift, reported
for each benchmark and for the average.
Average Clean and Drift are macro-averaged across six evaluation settings.
}
\label{tab:main_results}
\vspace{-3mm}
\footnotesize
\setlength{\tabcolsep}{3.0pt}
\setlength{\aboverulesep}{0.4ex}
\setlength{\belowrulesep}{0.65ex}
\setlength{\extrarowheight}{0.6pt}
\renewcommand{\arraystretch}{1.12}
\resizebox{\textwidth}{!}{%
\begin{tabular}{@{}cllV
  *{6}{>{\color{cleantext}}ccVcV}
  >{\color{cleantext}}ccVc@{}}
\toprule
\multirow{2}{*}{\textbf{Model}}
& \multirow{2}{*}{\textbf{Adaptation}}
& \multirow{2}{*}{\textbf{Method}}
& \multicolumn{3}{cV}{$V^{\star}$}
& \multicolumn{3}{cV}{HR-Bench 4K}
& \multicolumn{3}{cV}{VisualProbe-E}
& \multicolumn{3}{cV}{VisualProbe-M}
& \multicolumn{3}{cV}{VisualProbe-H}
& \multicolumn{3}{cV}{MMSearch}
& \multicolumn{3}{c}{Average} \\
\cmidrule(lr){4-6}
\cmidrule(lr){7-9}
\cmidrule(lr){10-12}
\cmidrule(lr){13-15}
\cmidrule(lr){16-18}
\cmidrule(lr){19-21}
\cmidrule(lr){22-24}
& &
& Clean & Drift & H
& Clean & Drift & H
& Clean & Drift & H
& Clean & Drift & H
& Clean & Drift & H
& Clean & Drift & H
& Clean & Drift & H \\
\midrule

\multirow{7}{*}[-3pt]{%
    \rotatebox[origin=c]{90}{\textbf{Qwen3-VL-4B}}%
} & None & Base
& 89.5 & 41.9 & 57.1
& 79.0 & 48.2 & 59.9
& 48.9 & 26.0 & 33.9
& 40.2 & 16.0 & 22.9
& 34.0 & 10.0 & 15.5
& 22.2 & 13.1 & 16.5
& 52.3 & 25.9 & 34.6 \\

\cmidrule(lr){2-24}
 & \multirow{2}{*}{\shortstack[l]{Test-time\\guidance}} & Drift note
& 90.6 & 34.6 & 50.1
& 77.5 & 48.2 & 59.4
& 51.9 & 22.1 & 31.0
& 35.2 & 16.0 & 22.0
& 32.0 & 9.0 & 14.0
& 20.5 & 14.9 & 17.3
& 51.3 & 24.1 & 32.8 \\

 &  & Changelog
& 89.5 & 38.7 & 54.0
& 79.0 & 50.8 & 61.8
& 48.9 & 27.5 & 35.2
& 40.2 & 17.2 & 24.1
& 34.0 & 12.0 & 17.7
& 22.2 & 12.5 & 16.0
& 52.3 & 26.5 & 35.1 \\

\cmidrule(lr){2-24}
 & \multirow{4}{*}{\shortstack[l]{Training-based\\adaptation}} & GRPO
& 88.5 & 47.6 & 61.9
& 81.2 & 58.5 & 68.0
& 53.4 & 32.8 & 40.6
& 39.1 & 20.3 & 26.7
& 43.0 & 16.0 & 23.3
& 19.9 & 13.1 & 15.8
& 54.2 & 31.4 & 39.7 \\

 &  & GRPO (privileged info)
& 86.9 & 50.3 & 63.7
& 79.5 & 59.2 & 67.9
& 48.9 & 31.3 & 38.2
& 39.5 & 20.3 & 26.8
& 36.0 & 14.0 & 20.2
& 24.6 & 16.7 & 19.9
& 52.6 & 32.0 & 39.8 \\

 &  & Self-demo OPSD
& 83.8 & 71.2 & 77.0
& 74.2 & 67.5 & 70.7
& 47.3 & 36.6 & 41.3
& 36.7 & 30.1 & 33.1
& 32.0 & 29.0 & 30.4
& 20.5 & 14.9 & 17.3
& 49.1 & 41.6 & 45.0 \\

 &  & \cellcolor{oursblue}\textbf{MMHealAgent (ours)}
& \cellcolor{oursblue}88.0 & \cellcolor{oursblue}\textbf{78.5} & \cellcolor{oursblue}\textbf{83.0}
& \cellcolor{oursblue}78.0 & \cellcolor{oursblue}\textbf{69.8} & \cellcolor{oursblue}\textbf{73.7}
& \cellcolor{oursblue}49.6 & \cellcolor{oursblue}\textbf{46.6} & \cellcolor{oursblue}\textbf{48.1}
& \cellcolor{oursblue}40.6 & \cellcolor{oursblue}\textbf{32.0} & \cellcolor{oursblue}\textbf{35.8}
& \cellcolor{oursblue}38.0 & \cellcolor{oursblue}\textbf{36.0} & \cellcolor{oursblue}\textbf{37.0}
& \cellcolor{oursblue}22.8 & \cellcolor{oursblue}\textbf{19.6} & \cellcolor{oursblue}\textbf{21.1}
& \cellcolor{oursblue}52.8 & \cellcolor{oursblue}\textbf{47.1} & \cellcolor{oursblue}\textbf{49.8} \\

\addlinespace[2pt]
\midrule
\addlinespace[2pt]
\multirow{7}{*}[-3pt]{%
    \rotatebox[origin=c]{90}{\textbf{Qwen3-VL-8B}}%
} & None & Base
& 89.5 & 43.5 & 58.5
& 82.8 & 53.0 & 64.6
& 51.9 & 21.4 & 30.3
& 38.3 & 19.5 & 25.8
& 41.0 & 16.0 & 23.0
& 23.4 & 18.5 & 20.7
& 54.5 & 28.7 & 37.6 \\

\cmidrule(lr){2-24}
 & \multirow{2}{*}{\shortstack[l]{Test-time\\guidance}} & Drift note
& 87.4 & 41.9 & 56.6
& 82.3 & 52.5 & 64.1
& 48.1 & 25.2 & 33.1
& 40.6 & 18.4 & 25.3
& 39.0 & 14.0 & 20.6
& 20.5 & 15.5 & 17.7
& 53.0 & 27.9 & 36.6 \\

 &  & Changelog
& 89.5 & 40.8 & 56.0
& 82.8 & 53.0 & 64.6
& 51.9 & 26.0 & 34.6
& 38.3 & 16.0 & 22.6
& 41.0 & 15.0 & 22.0
& 23.4 & 18.5 & 20.7
& 54.5 & 28.2 & 37.2 \\

\cmidrule(lr){2-24}
 & \multirow{4}{*}{\shortstack[l]{Training-based\\adaptation}} & GRPO
& 89.5 & 53.4 & 66.9
& 83.5 & 64.8 & 73.0
& 57.3 & 32.8 & 41.7
& 43.4 & 21.5 & 28.8
& 45.0 & 22.0 & 29.6
& 22.2 & 14.3 & 17.4
& 56.8 & 34.8 & 43.2 \\

 &  & GRPO (privileged info)
& 90.1 & 52.4 & 66.3
& 83.3 & 61.3 & 70.6
& 63.4 & 27.5 & 38.4
& 38.3 & 21.9 & 27.9
& 42.0 & 24.0 & 30.5
& 21.1 & 17.3 & 19.0
& 56.4 & 34.1 & 42.5 \\

 &  & Self-demo OPSD
& 90.1 & 64.4 & 75.1
& 78.3 & 62.3 & 69.4
& 52.7 & 34.4 & 41.6
& 36.7 & 25.8 & 30.3
& 28.0 & 23.0 & 25.3
& 21.6 & 19.0 & 20.2
& 51.2 & 38.2 & 43.7 \\

 &  & \cellcolor{oursblue}\textbf{MMHealAgent (ours)}
& \cellcolor{oursblue}90.6 & \cellcolor{oursblue}\textbf{83.8} & \cellcolor{oursblue}\textbf{87.1}
& \cellcolor{oursblue}80.5 & \cellcolor{oursblue}\textbf{77.5} & \cellcolor{oursblue}\textbf{79.0}
& \cellcolor{oursblue}52.7 & \cellcolor{oursblue}\textbf{47.3} & \cellcolor{oursblue}\textbf{49.9}
& \cellcolor{oursblue}41.0 & \cellcolor{oursblue}\textbf{37.5} & \cellcolor{oursblue}\textbf{39.2}
& \cellcolor{oursblue}41.0 & \cellcolor{oursblue}\textbf{38.0} & \cellcolor{oursblue}\textbf{39.4}
& \cellcolor{oursblue}23.4 & \cellcolor{oursblue}\textbf{22.6} & \cellcolor{oursblue}\textbf{23.0}
& \cellcolor{oursblue}54.9 & \cellcolor{oursblue}\textbf{51.1} & \cellcolor{oursblue}\textbf{52.9} \\

\bottomrule
\end{tabular}%
}
\end{table*}

\noindent \textbf{Observation-aligned drift gating.}
Recovery supervision begins only after the agent encounters an observation affected by tool drift.
During training, we compare the original and drifted responses to each tool call.
Let $t^\star$ denote the first policy-token position following the changed tool observation.
For a clean tool environment or whenever no observation is changed, we set $t^\star=\infty$.
We define the distillation target as
\begin{equation}
    q_t=
    \begin{cases}
        p_t^{\mathrm{anc}}, & t<t^\star,\\
        \widetilde{p}_t, & t\geq t^\star,
    \end{cases}
    \label{eq:gate}
\end{equation}
where $\widetilde{p}_t$ strengthens the demonstration-induced changes in $p_t^{\mathrm{rep}}$ relative to $p_t^{\mathrm{anc}}$, as defined below.
Thus, clean episodes and prefixes before the first affected observation receive base-policy supervision, while subsequent tokens receive demonstration-based recovery guidance.

The gate is determined by the training environment, not predicted by the student.
We do not train a separate drift detector or provide drift labels to the student.
Instead, the gated targets supervise how the student should respond to unaffected and drift-affected observations, encouraging it to learn when corrective behavior is appropriate from its interaction history.

\noindent \textbf{Context contrastive self-distillation.}
Even with recovery demonstrations, the context-conditioned teacher may still favor continuing without correction.
Simply matching $p_t^{\mathrm{rep}}$ therefore inherits this limitation.
Instead, we strengthen the changes in the teacher's predictions induced by the demonstrations, using $p_t^{\mathrm{anc}}$ as a reference motivated by ~\citep{li2023contrastive}.

Let $\mathcal{S}_t$ denote the top-$k$ tokens under $p_t^{\mathrm{rep}}$.
For each $v\in\mathcal{S}_t$, we define
\begin{equation}
    \log \widetilde{p}_t(v)
    =
    \log p_t^{\mathrm{rep}}(v)
    + \alpha \log\frac{p_t^{\mathrm{rep}}(v)}{p_t^{\mathrm{anc}}(v)}
    - \log Z_t,
    \label{eq:contrast}
\end{equation}
where $\alpha\geq0$ controls the contrast strength and $Z_t=
    \frac{
        \sum_{u\in\mathcal{S}_t}
        p_t^{\mathrm{rep}}(u)
        \exp\!\left(\alpha r_t(u)\right)
    }{
        \sum_{u\in\mathcal{S}_t}
        p_t^{\mathrm{rep}}(u)
    }$ is the normalization term that preserves the total probability mass of $\mathcal{S}_t$, where $r_t(u) = \log\frac{p_t^{\mathrm{rep}}(v)}{p_t^{\mathrm{anc}}(v)} $.
For tokens outside $\mathcal{S}_t$, we retain $\widetilde{p}_t(v)=p_t^{\mathrm{rep}}(v)$.
This contrast assigns greater relative weight to tokens whose probabilities increase under the recovery demonstrations, rather than merely sharpening the conditioned teacher's distribution.
With drift gating, it strengthens demonstration-induced changes only after an affected tool observation.
Our approach uses the contrast between teacher predictions with and without recovery demonstrations to construct observation-aligned supervision.

\noindent \textbf{Distillation objective.}
Let $p_{\theta,t}=\pi_\theta(\cdot\mid h_t)$.
We train the student to match the gated target $q_t$ using the forward KL divergence:
\begin{equation}
    \mathcal{L}_{\mathrm{CCSD}}(\theta)
    =\mathbb{E}_{\substack{
        (\boldsymbol{x},\delta)\sim P_{\mathrm{train}}\\
        \boldsymbol{y}\sim\pi_\theta(
            \cdot\mid\boldsymbol{x};\delta(\mathcal{T}))
    }}\!\left[
        \frac{1}{L}\sum_{t=1}^{L}
        D_{\mathrm{KL},k}
        (q_t\|p_{\theta,t})
    \right],
    \label{eq:ccsd}
\end{equation}
where $P_{\mathrm{train}}$ samples training inputs and clean or drifted tool environments.
For efficiency, $D_{\mathrm{KL},k}$ computes divergence over the top-$k$ target tokens, aggregating the remaining probability mass into one bucket.
The teacher remains frozen, with gradients updating only the student policy.
At inference, we use only the trained student policy $\pi_\theta$.
The agent must therefore initiate recovery from its interaction history, without drift labels or additional guidance.

\section{Experiments}
\subsection{Experimental Settings}
\label{sec:settings}

\noindent \textbf{Benchmarks.}
We use fine-grained perception and multimodal search benchmarks.
\vstar~\citep{wu2024v} and HR-Bench 4K~\citep{wang2025divide} ask multiple-choice questions about small details in high-resolution images.
VisualProbe~\citep{lai2026mini} is a visual-search benchmark of high-resolution images with small targets among many distractors, in three difficulty levels
The image-only end-to-end split of MMSearch~\citep{jiang2025mmsearch} asks for knowledge about depicted content that must be retrieved.
All the experiments are conducted on unseen drift settings.
Benchmark details are in the supplement.

\noindent \textbf{Metrics.}
We report accuracy (\%). Multiple-choice answers are scored by exact match, OCRBench-T by the rule of OCRBench, and the search benchmarks by an LLM judge.
For every agent, we report the clean accuracy, the accuracy under drift and the harmonic mean of them.

\noindent \textbf{Baselines.}
We use Qwen3-based models as base models.
\emph{GRPO} continues outcome-reward RL.
\emph{GRPO + privileged drift info} additionally samples one episode of every group with the repair demonstrations in its prompt.
\emph{Self-demo OPSD} is OPSD with our repair demonstrations as the context at every token.
More details are in the supplement.

\begin{table}[t]
\centering
\scriptsize
\caption{\textbf{Ablation studies of MMHealAgent}. H: harmonic mean accuracy on clean and drift settings. Ctx.: the self-teacher's context; RD = the five
self-seeded recovery demonstrations. Gate: drift gate; Contr.: context contrast.}
\label{tab:ablation}
\vspace{-3mm}
\setlength{\tabcolsep}{1.7pt}
\resizebox{\columnwidth}{!}{%
\begin{tabular}{@{}l c c c ccc ccc @{}}
\toprule
 & & & & \multicolumn{3}{c}{V$^*$} & \multicolumn{3}{c}{HR-4K} \\
\cmidrule(lr){5-7} \cmidrule(lr){8-10}
Variant & Ctx. & Gate & Contr. & Clean & Drift & HM & Clean & Drift & HM \\
\midrule
Base model & -- &  &  & 89.5 & 41.9 & 57.1 & 79.0 & 48.2 & 59.9 \\
\midrule
Self-recover w/o demos & Note &  &  & 86.4 & 41.9 & 56.4 & \textbf{80.2} & 48.2 & 60.2 \\
Self-recover & RD &  &  & 83.8 & 71.2 & 77.0 & 74.2 & 67.5 & 70.7 \\
+ gate & RD & \checkmark &  & 86.4 & 58.6 & 69.8 & 76.8 & 63.2 & 69.3 \\
+ contrast & RD &  & \checkmark & 83.2 & 74.3 & 78.5 & 75.0 & 68.5 & 71.6 \\
\rowcolor{oursblue}
\textbf{MMHealAgent~(Ours)} & RD & \checkmark & \checkmark & \textbf{88.0} & \textbf{78.5} & \textbf{83.0} & {78.0} & \textbf{69.8} & \textbf{73.7} \\
\bottomrule
\end{tabular}
}
\vspace{-15pt}
\end{table}

\noindent \textbf{Implementation details.}
\ours is built on Qwen3-VL-4B-Instruct~\citep{bai2025qwen3} and Qwen3-VL-8B-Instruct~\citep{bai2025qwen3}.
The training set contains 2k questions from the training sets of SenseSearch~\cite{chng2026sensesearch}. 1k of them run under a training drift and 1k run clean.
We train for two epochs with 32 episodes per step.
We use AdamW~\cite{loshchilov2019decoupledweightdecayregularization} with a constant learning rate of $10^{-6}$, $k=32$, and $\alpha=1$.
At test time every agent decodes greedily and may take $N=10$ turns.
More implementation details are in the supplement.

\begin{table}[t]
\centering
\scriptsize
\setlength{\tabcolsep}{2.6pt}
\caption{\textbf{Peformance of teacher according to the priviledged context.} (drift accuracy, \%).}
\label{tab:teacher}
\vspace{-3mm}
\resizebox{\columnwidth}{!}{%
\begin{tabular}{@{}l c cccccc c@{}}
\toprule
 & Valid set & \multicolumn{7}{c}{Test} \\
Teacher context &  & V$^*$ & HR-4K & OCR-T & VP-E & VP-M & VP-H & Avg \\
\midrule
None & 19.4 & 41.9 & 48.2 & 51.4 & 26.0 & 16.0 & 10.0 & 32.3 \\
\midrule
Drift note & 16.3 & 34.6 & 48.2 & \textbf{52.2} & 22.1 & 16.0 & 9.0 & 30.4 \\
Changelog & 14.3 & 38.7 & 50.8 & 46.6 & 27.5 & 17.2 & 12.0 & 32.1 \\
Repair note & 20.4 & 32.5 & 46.0 & 48.2 & 21.4 & 14.1 & 12.0 & 29.0 \\
Failure-point line & 16.3 &   {35.2} &   {40.5} &   {43.2} &   {21.8} &   {13.5} &   {8.4} &   {27.1} \\
\rowcolor{oursblue}
\textbf{Ours} & \textbf{45.9} & \textbf{70.2} & \textbf{66.2} & 48.8 & \textbf{38.9} & \textbf{32.0} & \textbf{26.0} & \textbf{47.0} \\
\bottomrule
\end{tabular}}
\end{table}
\begin{table}[t]
\centering
\caption{
\textbf{Selective recovery under drifts.}
Results for Qwen3-VL-4B (\%).
FPR measures the fraction of clean episodes with corrective action.
Among episodes with a drift-influenced output, FNR measures the fraction without corrective action, while RSR measures the fraction with both corrective action and a correct answer.
$^\dagger$Changelog guidance is provided only under drift so that its clean results are those of the base model.
}
\label{tab:recovery_behavior}
\vspace{-3mm}
\footnotesize
\setlength{\tabcolsep}{2.4pt}
\setlength{\aboverulesep}{0pt}
\setlength{\belowrulesep}{0pt}
\renewcommand{\arraystretch}{1.2}
\resizebox{\columnwidth}{!}{%
\begin{tabular}{@{}l ccc ccc ccc@{}}
\toprule
 & \multicolumn{3}{c}{\vstar} & \multicolumn{3}{c}{HR-Bench 4K} & \multicolumn{3}{c}{Average} \\
\cmidrule(lr){2-4} \cmidrule(lr){5-7} \cmidrule(l){8-10}
\textbf{Models} & FPR$\downarrow$ & FNR$\downarrow$ & RSR$\uparrow$ & FPR$\downarrow$ & FNR$\downarrow$ & RSR$\uparrow$
 & FPR$\downarrow$ & FNR$\downarrow$ & RSR$\uparrow$ \\
\midrule
\multicolumn{10}{@{}l}{\textbf{Qwen3-VL-4B}} \\
Base
& 0.0 & 100.0 & 0.0
& 0.6 & 100.0 & 0.0
& 0.3 & 100.0 & 0.0 \\
\cmidrule(lr){1-10}
\multicolumn{10}{@{}l}{\textit{Test-time guidance (no training)}} \\
\quad + Drift note
& 0.0 & 100.0 & 0.0
& 0.3 & 99.7 & 0.3
& 0.1 & 99.9 & 0.1 \\
\quad + Changelog
& 0.0$^\dagger$ & 100.0 & 0.0
& 0.6$^\dagger$ & 99.7 & 0.3
& 0.3$^\dagger$ & 99.9 & 0.1 \\
\cmidrule(lr){1-10}
\multicolumn{10}{@{}l}{\textit{Training-based adaptation}} \\
\quad + GRPO
& 0.0 & 100.0 & 0.0
& 0.0 & 99.7 & 0.3
& 0.0 & 99.9 & 0.1 \\
\quad + GRPO (privileged info)
& 0.0 & 100.0 & 0.0
& 0.9 & 99.4 & 0.6
& 0.5 & 99.7 & 0.3 \\
\quad + Self-demo OPSD
& 1.0 & 63.7 & 32.6
& 0.0 & 62.6 & 32.4
& 0.5 & 63.1 & 32.5 \\
\cmidrule(lr){1-10}
\rowcolor{oursblue}
\textbf{MMHealAgent-4B (ours)}
& 0.0 & \textbf{33.9} & \textbf{56.6}
& 0.6 & \textbf{39.0} & \textbf{43.4}
& 0.3 & \textbf{36.4} & \textbf{50.0} \\
\bottomrule
\end{tabular}%
}
\end{table}

\subsection{Experimental Results}
\label{sec:experimental_results}

\noindent \textbf{Robustness under silent tool drift.}
\Cref{tab:main_results} reports performance with intact and drifted tools across four datasets.
Silent drift substantially degrades the base agents: the average accuracy of Qwen3-VL-4B drops from 52.3\% to 25.9\%, and that of Qwen3-VL-8B from 54.5\% to 28.7\%.
In contrast, \textbf{MMHealAgent} achieves 47.1\% and 51.1\% drift accuracy at the two model scales, improving upon the corresponding base models by 21.2 and 22.4 percentage points, respectively.
Importantly, these gains do not come at the expense of clean-tool performance: average clean accuracy changes from 52.3\% to 52.8\% for 4B and from 54.5\% to 54.9\% for 8B.
Consequently, the clean-drift harmonic mean improves from 34.6 to 49.8 for 4B and from 37.6 to 52.9 for 8B.
The improvements are particularly pronounced on V$^*$ (41.9\% to 78.5\% for 4B) and VisualProbe-H (10.0\% to 36.0\% for 4B), indicating that the learned policy remains effective even when tool observations become misleading.

\noindent \textbf{Comparison with test-time guidance and training-based adaptation.}
We compare MMHealAgent with methods that provide drift information at inference time and those that adapt the policy through training (\cref{tab:main_results}).
For Qwen3-VL-4B, supplying a drift note or a prior changelog without training yields 24.1\% and 26.5\% average drift accuracy, respectively, compared with 25.9\% for the base model.
Training with GRPO increases drift accuracy to 31.4\%, and GRPO with privileged drift information reaches 32.0\%.
Self-demo OPSD performs better under drift (41.6\%) but reduces clean accuracy from 52.3\% to 49.1\%, illustrating the trade-off of directly distilling a demonstration-conditioned teacher.
MMHealAgent instead improves drift accuracy by a further 5.5 points over self-demo OPSD while recovering 3.7 points of clean accuracy.
These results motivate our central design: recovery-oriented teacher guidance should be aligned with drift-affected observations rather than applied indiscriminately throughout the trajectory.
\begin{figure}[t!]
  \centering
  \includegraphics[width=0.8\linewidth]{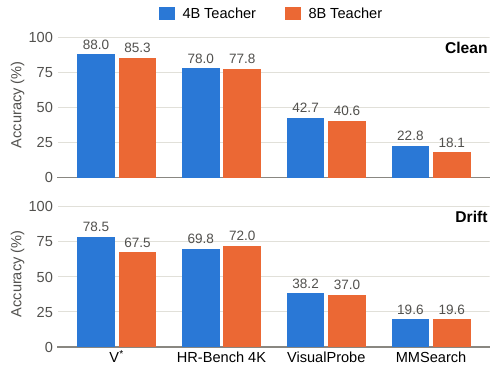}
  \captionsetup{skip=2mm}
  \caption{\textbf{Effect of larger teacher on the 4B student.}
Each teacher reads its own repair demonstrations.
VisualProbe is averaged over E/M/H.}
  \label{fig:teacher}
  \vspace{-15pt}
\end{figure}
\begin{figure*}[!ht] 
    \centering
    \includegraphics[width=1.0\linewidth]{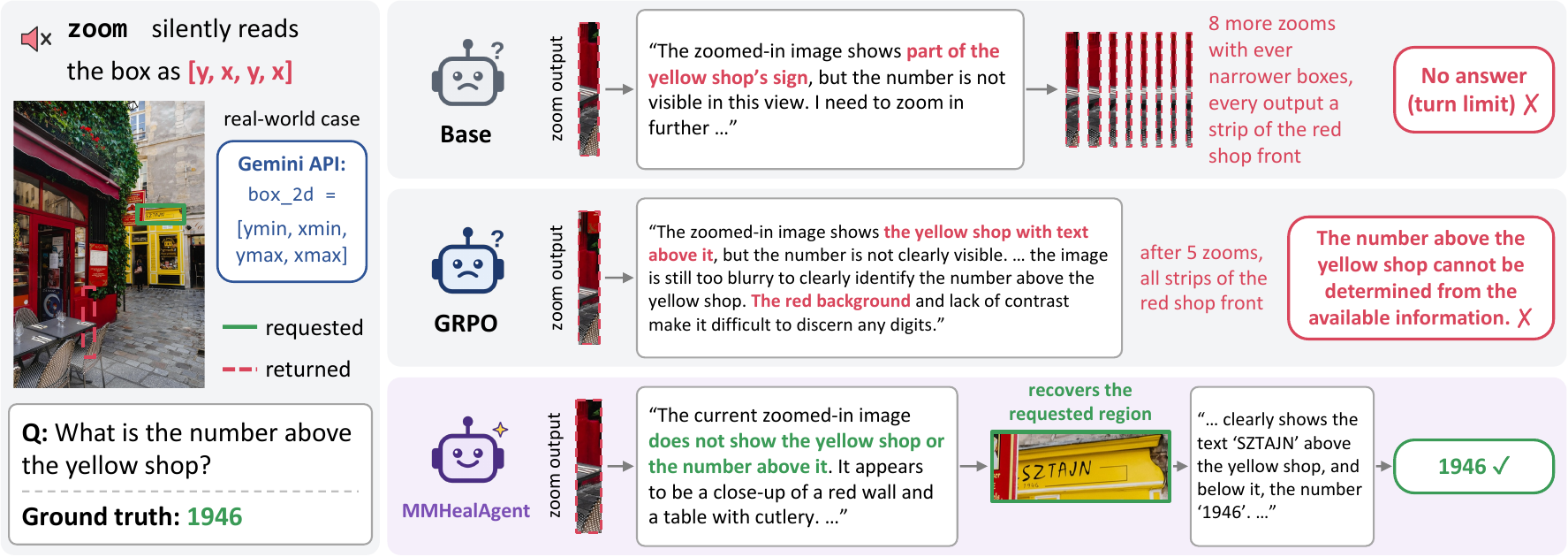}
    \captionsetup{skip=2mm}
    \caption{\textbf{Qualitative Results of MMHealAgent} in comparison of the base model and GRPO.}
    \label{fig:qual}
\end{figure*}

\subsection{Analysis}
\label{sec:analysis}

\noindent \textbf{Contributions of observation-aligned gating and context contrast.}
We ablate the two components of CCSD on V$^*$ and HR-Bench 4K in \cref{tab:ablation}.
Using self-seeded repair demonstrations without either component improves drift accuracy but reduces clean performance.
Adding the drift gate alone improves clean accuracy from 83.8\% to 86.4\% on V$^*$ and from 74.2\% to 76.8\% on HR-Bench 4K. 
However, drift accuracy decreases from 71.2\% to 58.6\% and from 67.5\% to 63.2\%, respectively.
By contrast, context contrast alone raises drift accuracy to 74.3\% and 68.5\%, while providing limited clean-performance preservation.
All components contribute to the strongest balance.
The full model reaches 88.0\%/78.5\% clean/drift accuracy on V$^*$ and 78.0\%/69.8\% on HR-Bench 4K, achieving the best harmonic means of 83.0\% and 73.7\%.
This complementary pattern supports the roles of the two components: the gate anchors the policy when recovery supervision is unnecessary, whereas context contrast strengthens the demonstration-induced signal where it is applied.

\noindent \textbf{Effectiveness of recovery-oriented teacher context.}
\Cref{tab:teacher} evaluates the frozen teacher under different forms of privileged context, before distillation into the student.
The detailed context descriptions are in the supplement.
Generic notes, changelogs, repair notes, and single failure-point lines yield average drift accuracies between 27.1\% and 32.1\%, compared with 32.3\% without context.
In contrast, conditioning the teacher on our self-seeded repair demonstrations increases average drift accuracy to 47.0\%, an improvement of 14.7 points over the unconditioned teacher and 14.9 points over the strongest alternative context.
The advantage is also apparent on the validation set (45.9\% versus 19.4\% without context) and on V$^*$ (70.2\% versus 41.9\%).
These results suggest that successful recovery trajectories provide more useful privileged supervision than directly presenting drift descriptions or isolated hints, motivating our demonstration bootstrapping procedure.

\noindent\textbf{Selective recovery under silent tool drift.}
We evaluate corrective behavior on V$^*$ and HR-Bench 4K under  drift settings (\cref{tab:recovery_behavior}).
We count a corrective action when, after the first zoom output, the agent takes at least one different action before answering and makes no same mistakes.
The false positive rate (FPR) measures the percentage of clean episodes with such an action.
Among episodes whose zoom output is altered by drift, the false negative rate (FNR) measures the percentage without a corrective action, while the recovery success rate (RSR) measures the percentage with both a corrective action and a correct final answer.
The base model, test-time guidance, and GRPO variants exhibit average FNRs of at least 99.7\%, indicating that these methods rarely satisfy this correction criterion.
In contrast, \textbf{MMHealAgent} reduces average FNR from 63.1\% with self-demo OPSD to 36.4\% and increases RSR from 32.5\% to 50.0\%, while maintaining an FPR of 0.3\%, matching the base model.
These results are consistent with CCSD's goal of encouraging corrective behavior after affected observations without increasing unnecessary corrections under clean tools.

\noindent{\textbf{Effect of the larger teacher.}}
\cref{fig:teacher} compares the Qwen3-VL-4B student trained with a 4B self-teacher (4B Teacher) or a Qwen3-VL-8B teacher (8B Teacher), with each teacher conditioned on its own repair demonstrations.
The student trained with the 4B Teacher achieves higher clean accuracy across all four benchmarks.
Under drift, the 4B setting also performs better on V$^{*}$ and VisualProbe, with the largest advantage on V$^{*}$ (78.5\% vs.\ 67.5\%).
The 8B setting achieves higher drift accuracy on HR-Bench 4K (72.0\% vs.\ 69.8\%), while both settings achieve 19.6\% on MMSearch.
These results suggest that a larger teacher does not consistently improve student performance in this setup, supporting our use of the 4B self-teacher.

\noindent \textbf{Qualitative results.}
\cref{fig:qual} compares the base agent, GRPO, and \ours under silent tool drift.
The task is to read the number above a yellow shop, but the zoom tool silently interprets the bounding box as $[y_{\min}, x_{\min}, y_{\max}, x_{\max}]$, following the Gemini API convention, returning a strip of the red shopfront instead.
The base and GRPO agents mistake the returned region for the yellow shop and fail despite repeated zoom attempts.
In contrast, \ours recognizes that the crop does not show the yellow shop or the number above it, adjusts its approach, and obtains the correct region to read ``1946''.
This illustrates how \ours responds to misleading tool observations and recovers to complete the task.

\section{Conclusion}
We propose \textbf{MMHealAgent}, a multimodal agent trained with drift-gated Context-Contrastive Self-Distillation (CCSD) to recover from silent tool drift without inference-time guidance.
We introduce an automated framework that generates and verifies silent drifts using composable behavior-change primitives grounded in real-world tool conventions and implementation differences.
Self-seeded repair demonstrations provide in-context recovery examples for a frozen self-teacher without a stronger external model.
CCSD anchors the student to the original policy before drift-affected observations and during clean episodes, while context contrast amplifies demonstration-induced shifts toward corrective actions afterward.
Experiments show improved accuracy and corrective behavior under silent drift, while preserving performance with intact tools.

\section*{LLM Usage Statement}
The authors designed the method and experiments, interpreted the results,
and take responsibility for the final manuscript. Claude Code (Anthropic)
and Codex (OpenAI) assisted with writing and debugging scripts for
experiments, evaluation, analysis, and figure and table preparation.
The authors used these tools and ChatGPT (OpenAI) to polish the prose and
help draft selected passages from their own outlines.
{
    \small
    \bibliographystyle{unsrt}
    \bibliography{main}
}


\end{document}